\documentclass[10pt,twocolumn,letterpaper]{article}

\usepackage[pagenumbers]{cvpr} 

\usepackage{tikz}
\usetikzlibrary{tikzmark}
\usepackage{booktabs}
\usepackage{multirow}
\usepackage{cuted}
\usepackage{stfloats}
\definecolor{cvprblue}{rgb}{0.21,0.49,0.74}
\definecolor{darkgreen}{RGB}{30,100,30}
\usepackage[pagebackref,breaklinks,colorlinks,allcolors=cvprblue]{hyperref}
\usepackage{amsmath}

\def\confName{CVPR}
\def\confYear{2027}

\title{SoftFER: Rethinking Facial Expression Recognition from a Human-Inspired Perspective}

\author{Mohammad Mehdi Hosseini\\
{\tt\small mohammadmehdi.hosseini@du.edu}
\and
Nader Lobandi\\
{\tt\small nader.lobandi@du.edu}
\and
Lombe Chileshe\\
{\tt\small lombe.chileshe@du.edu}
\and
Mohammad H. Mahoor\\
{\tt\small mohammad.mahoor@du.edu}
\\
University of Denver\\
2199 S. University Blvd., Denver, CO 80208\\
}

\begin{document}
\maketitle

\begin{strip}
    \centering
    \includegraphics[width=0.96\textwidth]{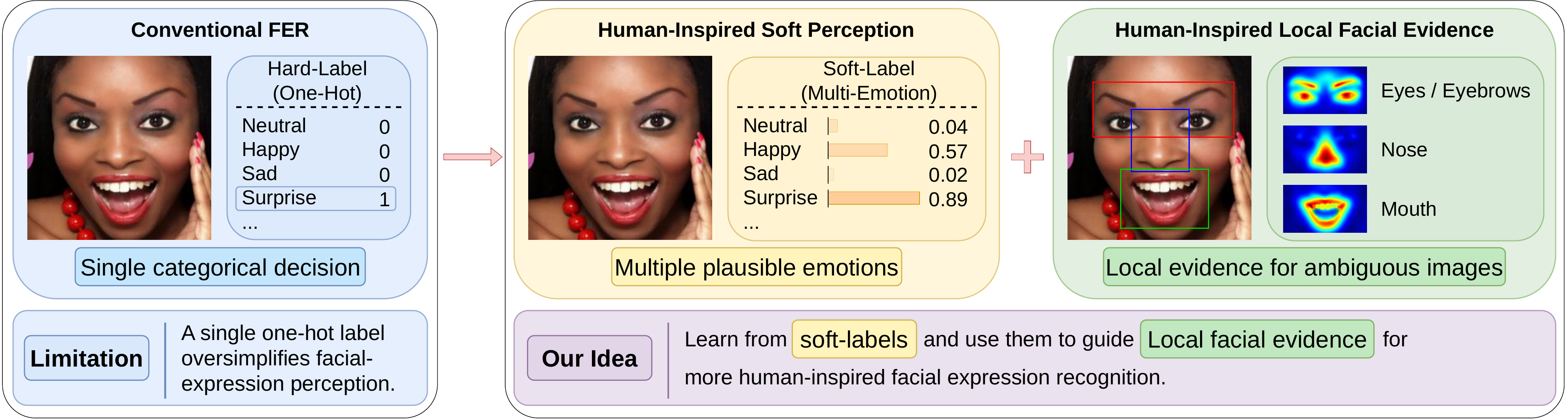}
    \vspace{0mm}
    \refstepcounter{figure}
    \label{fig:general_idea}
    \begin{minipage}{0.96\textwidth}
        \small
        \vspace{5mm}
        Figure \thefigure.
        Motivation of SoftFER. Conventional FER reduces a face to one categorical target, whereas the soft-labels provided by AffectNet+ describe several plausible emotions and were shown through human evaluation to better reflect facial-expression perception. SoftFER preserves the hard-label task, uses compatible soft-label information as auxiliary supervision, and uses the
        resulting ambiguity signal to guide local facial evidence from the eyes/eyebrows, nose, and mouth.
        \vspace{5mm}
    \end{minipage}
\end{strip}

\begin{abstract}
Facial Expression Recognition (FER) is commonly formulated as a single-label classification problem, even though facial expressions often convey several plausible emotions simultaneously. This formulation discards information about competing emotions that may better reflect how people perceive facial expressions. We introduce \textbf{SoftFER}, a human-inspired FER framework that uses the multi-emotion soft-labels of AffectNet+ without replacing the conventional categorical objective. Our first component, \emph{Compatibility-Weighted Soft-Label Supervision (CWS)}, learns from an auxiliary soft-label head while reducing contradictory soft supervision according to its agreement with the hard label. Our second component, \emph{Soft-Label-Guided Local Facial Evidence (LFE)}, uses the predicted soft-label structure to estimate expression ambiguity, weight landmark-guided facial regions, and selectively refine the primary FER prediction through a protected residual correction. SoftFER reaches \textbf{64.25\%} accuracy on the full eight-class AffectNet+ evaluation with only a small parameter increase over POSTER++, and improves the retrained backbone across multiple AffectNet+ subsets and four external FER datasets. Detailed ambiguity analysis further shows that the local branch provides its strongest validation gain on highly ambiguous samples. These results suggest that modeling multi-emotion soft-labels that have been shown through human evaluation to better reflect facial-expression perception can complement one-hot FER supervision and provide a useful signal for when local facial evidence should influence recognition. The code will be made publicly available upon publication.
\end{abstract}

\section{Introduction}
\label{sec:introduction}
Facial Expression Recognition (FER) is a central problem in affective computing, with applications in human--computer interaction, social robotics, healthcare, driver monitoring, and behavioral analysis. Despite strong progress in representation learning, FER remains challenging because expressions can be subtle, mixed, person-dependent, and affected by pose, illumination, occlusion, and annotation uncertainty~\cite{hosseini2025faces}. A more fundamental limitation is that most FER systems are trained as if every facial image expresses exactly one emotion. The training target is therefore usually a one-hot categorical label, even when the face contains visible evidence of several plausible expressions.

Humans do not necessarily perceive facial affect in this strictly categorical manner. Human perception studies suggest that facial expressions can be multidimensional and subjective, with multiple emotions contributing to the interpretation of the same face~\cite{bryant2022multi}. A face labeled as ``surprise,'' for example, may still contain visible evidence of fear or happiness. These secondary cues are not simply noise; they can reflect genuine ambiguity in the observed expression. When only the dominant label is used, the model is encouraged to ignore this additional information. Existing FER work has addressed ambiguity through uncertainty estimation, label smoothing, generated label distributions, noisy-label modeling, or sample reweighting, but these approaches often infer ambiguity indirectly from the model itself rather than using multi-emotion soft-label information whose perceptual relevance has been evaluated by humans.

AffectNet+~\cite{fard2025affectnet+} is a revision of AffectNet~\cite{mollahosseini2017affectnet} and provides an opportunity to study this issue more directly. In addition to a categorical label, each image includes an eight-dimensional soft-label vector describing the presence of Neutral, Happy, Sad, Surprise, Fear, Disgust, Anger, and Contempt. Human evaluation reported with AffectNet+ showed that these soft-labels better reflect human perception of facial expressions than a single categorical description. We argue that these soft-labels should not replace the categorical objective. Instead, they should complement it in two ways: first, as richer supervision for representation learning, and second, as a signal indicating when an expression is sufficiently ambiguous to justify stronger local facial analysis.

Figure~\ref{fig:general_idea} summarizes this human-inspired view. Conventional FER reduces a face to one categorical decision. SoftFER retains this decision as the primary task, but also learns from multiple plausible emotions and uses the resulting ambiguity to guide local evidence from the eyes/eyebrows, nose, and mouth. The design is intentionally conservative: the hard-label branch remains the main FER predictor, soft-label supervision is down-weighted when it conflicts with the categorical annotation, and local evidence is introduced only through a bounded residual correction.

We build on POSTER++~\cite{mao2025poster++} and introduce two complementary components. \emph{Compatibility-Weighted Soft-Label Supervision} (CWS) adds an auxiliary soft-label head and scales its loss according to the support that the AffectNet+ soft-label gives to the categorical class. \emph{Soft-Label-Guided Local Facial Evidence} (LFE) then reuses the predicted soft-label structure to estimate ambiguity, weight three facial regions, and refine the main FER logits through a protected residual. Together, CWS and LFE connect multi-emotion soft-label supervision with ambiguity-aware local reasoning in a unified FER framework.

\noindent\textbf{Our contributions are threefold.} \textbf{(1)} We introduce a compatibility-weighted strategy for learning from the multi-emotion soft-labels provided by AffectNet+ while retaining the conventional hard-label FER objective. \textbf{(2)} We use the learned soft-label structure not only as training supervision, but also as an ambiguity signal that controls when and how local facial evidence modifies the primary prediction. \textbf{(3)} We provide an extensive evaluation on AffectNet+ and four external FER datasets, including component-wise gains, ambiguity-level behavior, compatibility-weight analysis, cross-dataset evaluation, and class-level error analysis. The full CWS+LFE model reaches \textbf{64.25\%} accuracy on the eight-class AffectNet+ evaluation, outperforming the compared state-of-the-art methods while introducing only a small parameter overhead over POSTER++. Moreover, evaluation on four additional FER datasets shows that the proposed components consistently improve the accuracy of the base model across datasets, with gains of up to 1.23 percentage points. These results indicate that the benefit of the proposed soft-label and local-evidence mechanisms is not limited to AffectNet+, but transfers across different FER datasets.

\section{Literature Review}
\label{sec:literature_review}

\paragraph{Facial Expression Recognition.}
Recent FER methods mainly improve facial representations under high intra-class variation, low inter-class difference, and uncontrolled conditions. Transformer- and attention-based methods increasingly model interactions between local facial regions and global facial structure \cite{zhang2022improving,yang2024cl,sun2024facial}. POSTER~\cite{zheng2023poster} combines landmark and image features through multi-scale cross-attention, while POSTER++~\cite{mao2025poster++} simplifies the architecture with lower complexity. NKF~\cite{so2025facial}, PLNET~\cite{guo2026plnet}, and LA-Net~\cite{wu2023net} further exploit facial landmarks or structural information, while QCS~\cite{wang2025qcs} uses cross-image similarity learning. Other methods focus on noisy, biased, or corrupted data. Face2Exp~\cite{zeng2022face2exp} studies dataset bias, while FERMixNet~\cite{huang2024fermixnet} improves robustness to occlusion. Ada-DF~\cite{liu2024ada}, D2SP~\cite{wang2025d2sp}, D$^3$FER~\cite{tang2026d}, and CLEX~\cite{wang2026clex} address different forms of noisy or unreliable supervision. Recent analyses also show that dataset composition and demographic bias can affect FER generalization \cite{hosseini2025faces}. Related dynamic FER studies investigate alternative learning strategies for modeling expression evolution \cite{wang2023rethinking}.

\begin{figure*}[t]
\centering
\includegraphics[width=1.0\linewidth]{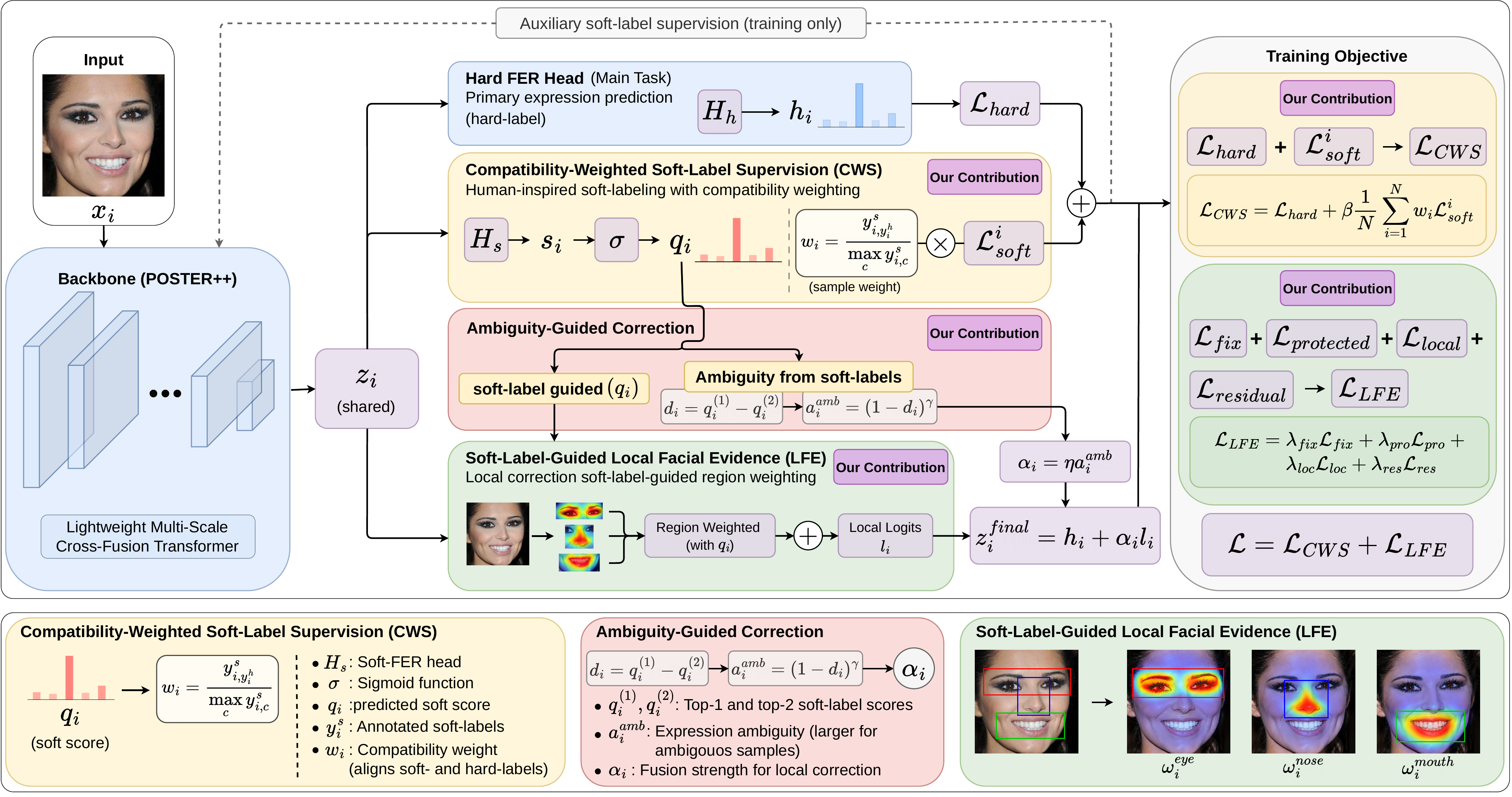}
\caption{Overview of SoftFER. The POSTER++ backbone feeds the primary hard-label FER head and an auxiliary soft-label head. CWS scales soft-label supervision using the agreement between AffectNet+ soft-labels and the categorical target. LFE uses predicted soft-label scores to estimate ambiguity, condition landmark-guided facial regions, and produce a bounded residual correction. The complete objective preserves hard-label FER while using soft-label information for both representation learning and ambiguity-guided local refinement.}
\label{fig:proposed_method}
\end{figure*}

\paragraph{Soft-Label Learning.}
Soft targets are widely used to encode uncertainty and class relationships, including knowledge distillation, label smoothing, and augmentation-aware supervision~\cite{yuan2020revisiting,liu2023soft,sun2024logit}. Human perception of facial expressions is also multidimensional and subjective, with several emotions potentially contributing to the interpretation of the same face~\cite{bryant2022multi}. In FER, prior work has generated or learned label distributions from expression correlations, action units, landmarks, valence-arousal information, augmented samples, or latent relations among expressions \cite{gan2019facial,chen2020label,le2023uncertainty,shin2024noisy,jiang2024joint,xu2024learning}. However, most of these methods construct or normalize a distribution for the model to imitate. Our setting instead uses the multi-emotion soft-labels provided by AffectNet+, whose human evaluation showed that they better describe human perception of facial expressions than a single categorical description.

\paragraph{Ambiguity-Aware FER.}
Ambiguity-aware methods such as SCN, DMUE, RUL, EAC, and NLA estimate uncertainty from confidence, sample relations, learning dynamics, or relabeling~\cite{wang2020suppressing,she2021dive,zhang2021relative,zhang2022learn,lee2025navigating}. Annotation inconsistency is another source of uncertainty: Chen and Joo~\cite{chen2021understanding} study annotation bias in FER, while Yu et al.~\cite{yu2024joint} address inconsistent labeling criteria across datasets. Metric-learning approaches also improve class separation by accounting for varying relationships among expression categories \cite{yang2024multi}. More recent approaches explicitly separate ambiguity types or dynamically modify supervision \cite{min2026rethinking,yang2026dynamic}. These studies show that uncertain samples should not be treated identically to confident ones, but the use of AffectNet+ multi-emotion soft-label ambiguity to guide local facial evidence remains underexplored.

\section{Methodology}
\label{sec:methodology}
Our goal is to use the additional information in AffectNet+
soft-labels while preserving hard-label FER as the primary
task. Figure~\ref{fig:proposed_method} shows the complete framework. For an input image $x_i$, POSTER++ extracts a shared global representation $\mathbf{z}_i$ for the primary FER prediction and CWS. For LFE, intermediate spatial backbone features $\mathbf{F}_i$ are used to extract region-specific facial evidence, as detailed in Sec.~\ref{sec:lfe}.

\subsection{Hard-Label FER Backbone}
\label{sec:hard_backbone}
The POSTER++ backbone~\cite{mao2025poster++} produces a shared representation $\mathbf{z}_i$. The primary FER head outputs $\mathbf{h}_i=H_h(\mathbf{z}_i)\in\mathbb{R}^{8}$ and is optimized using the standard cross-entropy objective
\begin{equation}
\label{eq:hard_loss}
\mathcal{L}_{hard}=-\frac{1}{N}\sum_{i=1}^{N}\log P(y_i^h\mid x_i),
\end{equation}
where $y_i^h$ is the categorical expression label. This branch remains the primary recognition task throughout the framework and is the prediction that the local branch later refines.

\subsection{Compatibility-Weighted Soft-Label Supervision (CWS)}
\label{sec:cws}
For each image, AffectNet+ provides a soft-label vector $\mathbf{y}_i^s\in[0,1]^8$. We add a second head $\mathbf{s}_i=H_s(\mathbf{z}_i)$ and train it using binary cross-entropy over the eight independent emotion scores:
\begin{equation}
\label{eq:soft_loss}
\begin{aligned}
\mathcal{L}_{soft}^{i}
&=-\frac{1}{8}\sum_{c=1}^{8}\Big[
y_{i,c}^{s}\log\sigma(s_{i,c}) +\\
&\qquad
(1-y_{i,c}^{s})\log(1-\sigma(s_{i,c}))
\Big].
\end{aligned}
\end{equation}
Unlike a normalized label distribution, these scores are treated independently because several emotions can receive substantial soft-label values for the same face.

Applying the soft loss with equal strength to every sample can introduce contradictory supervision when the categorical class is not the most strongly supported emotion in the soft-label vector. We therefore define a continuous compatibility weight and use it in the auxiliary objective:
\begin{equation}
\label{eq:cws}
\begin{aligned}
w_i &= \frac{y^s_{i,y_i^h}}{\max\limits_c y^s_{i,c}},\\
\mathcal{L}_{\mathrm{CWS}} &= \mathcal{L}_{hard}+\beta\frac{1}{N}\sum_{i=1}^{N}w_i\mathcal{L}_{soft}^{i}.
\end{aligned}
\end{equation}
Here, $w_i\in[0,1]$ equals one when the categorical class is also the dominant soft-label emotion and decreases as another emotion receives stronger support. For example, if the categorical label is \emph{Surprise} but the soft-label vector assigns higher probability to \emph{Fear}, then $w_i<1$, reducing the influence of the conflicting soft-label supervision. Conversely, when the soft-label distribution strongly supports \emph{Surprise}, $w_i$ approaches one and the auxiliary signal is fully utilized. Thus, every sample continues to optimize the main FER task, while soft-label supervision contributes in proportion to its compatibility with the categorical label.

\subsection{Soft-Label-Guided Local Facial Evidence}
\label{sec:lfe}

The second component uses the learned soft-label prediction to decide \emph{where} and \emph{when} local facial evidence should modify the global FER decision. The soft probabilities are $\mathbf{q}_i=\sigma(\mathbf{s}_i)$. In addition to the shared representation $\mathbf{z}_i$, POSTER++ provides a spatial feature map $\mathbf{F}i$ that preserves the spatial structure of the face before global aggregation. Facial landmarks define three regions, $\mathcal{R}=\{$eyes/eyebrows, nose, mouth$\}$. For each region $r$, ROI pooling extracts a local representation from $\mathbf{F}i$:
\begin{equation}
\label{eq:local_region}
\mathbf{e}_{i,r}=\phi\left(ROI\left(\mathbf{F}_i,\mathbf{B}_{i,r}\right)\right),
\end{equation}
where $\mathbf{B}_{i,r}$ is the landmark-derived region box and $\phi(\cdot)$ is the local encoder.

\paragraph{Soft-label-conditioned region weighting.}
Different ambiguous expressions can depend on different facial regions. We therefore encode the predicted soft-label scores into a context representation $\mathbf{c}_i=\psi(\mathbf{q}_i)$ and combine this context with each local region feature $\mathbf{e}_{i,r}$. A scoring function $g(\cdot)$ produces a region relevance score $a_{i,r}$, which is normalized across the three facial regions to obtain the region weight $\omega_{i,r}$. The weighted local representation $\mathbf{f}_i^{loc}$ is then formed by aggregating the region features according to these weights, and a local classifier $H_{loc}$ maps this representation to the local expression logits $\mathbf{l}_i$:
\begin{equation}
\label{eq:region_weighting}
\begin{aligned}
a_{i,r} &= g([\mathbf{e}_{i,r};\mathbf{c}_i]),\qquad
\omega_{i,r}=\frac{\exp(a_{i,r})}{\sum_{k\in\mathcal{R}}\exp(a_{i,k})},\\
\mathbf{f}_i^{loc} &= \sum_{r\in\mathcal{R}}\omega_{i,r}\mathbf{e}_{i,r},\qquad
\mathbf{l}_i=H_{loc}(\mathbf{f}_i^{loc}).
\end{aligned}
\end{equation}
The learned region weights therefore depend on both local appearance and the current soft-label pattern, rather than assigning a fixed importance to a facial area.

\paragraph{Ambiguity-guided residual fusion.}
Let $q_i^{(1)}$ and $q_i^{(2)}$ denote the largest and second-largest entries of $\mathbf{q}_i$. A small top-two margin indicates that multiple emotions receive similar support. We convert this margin into an ambiguity score and use it to bound the strength of the local correction:
\begin{equation}
\label{eq:ambiguity_score}
\begin{aligned}
d_i &= q_i^{(1)}-q_i^{(2)},\qquad a_i^{amb}=(1-d_i)^{\gamma},\\
\alpha_i &= \eta a_i^{amb},\qquad
\mathbf{z}_i^{final}=\mathbf{h}_i+\alpha_i\mathbf{l}_i.
\end{aligned}
\end{equation}
Consequently, a clear sample receives a small residual, whereas a highly ambiguous face can receive a stronger contribution from local facial evidence. The maximum correction remains explicitly bounded by $\eta$.

\paragraph{Protected correction objective.}
The local branch should correct primary-head errors without unnecessarily changing predictions that are already correct. We therefore partition a mini-batch into $\mathcal{E}=\{i:\arg\max\limits_c h_{i,c}\neq y_i\}$ and $\mathcal{C}=\{i:\arg\max\limits_c h_{i,c}=y_i\}$. For samples in $\mathcal{E}$, the corrected logits are optimized using cross-entropy. For samples in $\mathcal{C}$, a temperature-based KL term keeps the final distribution close to the original hard prediction:
\begin{equation}
\label{eq:fix_protect}
\begin{aligned}
\mathcal{L}_{fix} &= \frac{1}{|\mathcal{E}|}\sum_{i\in\mathcal{E}}CE(\mathbf{z}_i^{final},y_i),\\
\mathcal{L}_{protect} &= \frac{T^2}{|\mathcal{C}|}\sum_{i\in\mathcal{C}}D_{KL}\!\left(
\operatorname{softmax}\!\frac{\mathbf{h}_i}{T}\,\middle\|\,
\operatorname{softmax}\!\frac{\mathbf{z}_i^{final}}{T}\right).
\end{aligned}
\end{equation}
On the other hand, the local logits are additionally trained with an ambiguity-weighted classification loss. We define the sample weight $\rho_i=\rho_{min}+(1-\rho_{min})a_i^{amb}$, 
where $\rho_i\in[\rho_{min},1]$ controls the contribution of sample $i$ to the local classification loss according to its ambiguity. Samples with larger $a_i^{amb}$ receive larger weights, encouraging the local branch to focus more strongly on ambiguous expressions, while $\rho_{min}$ preserves a minimum contribution from less ambiguous samples. Defining also the residual correction as $\mathbf{r}_i=\alpha_i\mathbf{l}_i$, we use
\begin{equation}
\label{eq:local_losses}
\begin{aligned}
\mathcal{L}_{local} &= \frac{\sum_i\rho_i CE(\mathbf{l}_i,y_i)}{\sum_i\rho_i},\qquad
\mathcal{L}_{res}=\frac{1}{NC}\sum_i\|\mathbf{r}_i\|_2^2,\\
\mathcal{L}_{\mathrm{LFE}} &=
\lambda_{fix}\mathcal{L}_{fix}
+\lambda_{protect}\mathcal{L}_{protect}\\
&\quad
+\lambda_{local}\mathcal{L}_{local}
+\lambda_{res}\mathcal{L}_{res}.
\end{aligned}
\end{equation}
The full training objective is $\mathcal{L}=\mathcal{L}_{\mathrm{CWS}}+\mathcal{L}_{\mathrm{LFE}}$. In this way, the first component changes how soft-label information supervises the shared representation, while the second uses the learned soft-label structure to control local correction at the prediction level.

\section{Experimental Results}
\label{sec:experimental_results}

\subsection{Experimental Setup}
\label{sec:experimental_setup}
\paragraph{Dataset and protocol.}
We train and validate on AffectNet+~\cite{fard2025affectnet+, mollahosseini2017affectnet}, which provides multi-emotion soft-labels alongside categorical labels. We use all eight classes: Neutral, Happy, Sad, Surprise, Fear, Disgust, Anger, and Contempt. Our protocol contains 287,651 training images and 4,000 validation images. We also evaluate the Easy, Challenging, and Difficult subsets to analyze performance across different expression difficulty levels.

\paragraph{Models and metrics.}
Using POSTER++~\cite{mao2025poster++} as the common backbone, we evaluate three configurations: \emph{Base}, trained with hard labels; \emph{CWS}, which adds Compatibility-Weighted Soft-Label Supervision; and \emph{Full}, which combines CWS and LFE. Accuracy is the primary metric, with Precision, Recall, and F1-score also reported. All variants use the same preprocessing and evaluation protocol. Experiments were conducted on NVIDIA V100 (32 GB), RTX 5090 (32 GB), and two GTX 1080 Ti (11 GB) GPUs.

\begin{table}[b]
\centering
\caption{Comparison with representative state-of-the-art methods on the full eight-class AffectNet+ evaluation. Params denotes the approximate number of parameters used during inference, in millions.}
\label{tbl:sota_models_acc}

\resizebox{\linewidth}{!}{
\setlength{\tabcolsep}{13pt}
\begin{tabular}{lccc}
\hline
\textbf{Method} & \textbf{Year} & \textbf{Params (M)} & \textbf{Acc. (\%)} \\
\hline
Ada-DF~\cite{liu2024ada}       & 2024 & 22.05 & 62.00 \\
DAN~\cite{wen2023distract}       & 2023 & 19.72 & 62.09 \\
D\(^{3}\)FER~\cite{tang2026d} & 2026 & 11.20 & 62.38 \\
POSTER~\cite{zheng2023poster}       & 2023 & 71.80 & 63.34 \\
QCS~\cite{wang2025qcs}          & 2025 & 66.58 & 63.45 \\
POSTER++~\cite{mao2025poster++}     & 2025 & 43.70 & 63.77 \\
PF-ViT~\cite{10744555}       & 2025 & N/A & 64.10 \\
\textbf{SoftFER (Ours)} & 2027 & 43.79 & \textbf{64.25} \\
\hline
\end{tabular}
}

\vspace{1mm}
\begin{minipage}{\linewidth}
\footnotesize
\textit{Note: QCS reports an accuracy of 64.30\% on AffectNet (the same data of AffectNet+). Using the same eight-class evaluation setting in our implementation, we obtained 63.45\%. Therefore, the value reported in this table corresponds to our reproduced result.}
\end{minipage}

\end{table}

\begin{figure*}[t]
\centering
\includegraphics[width=1.0\linewidth]{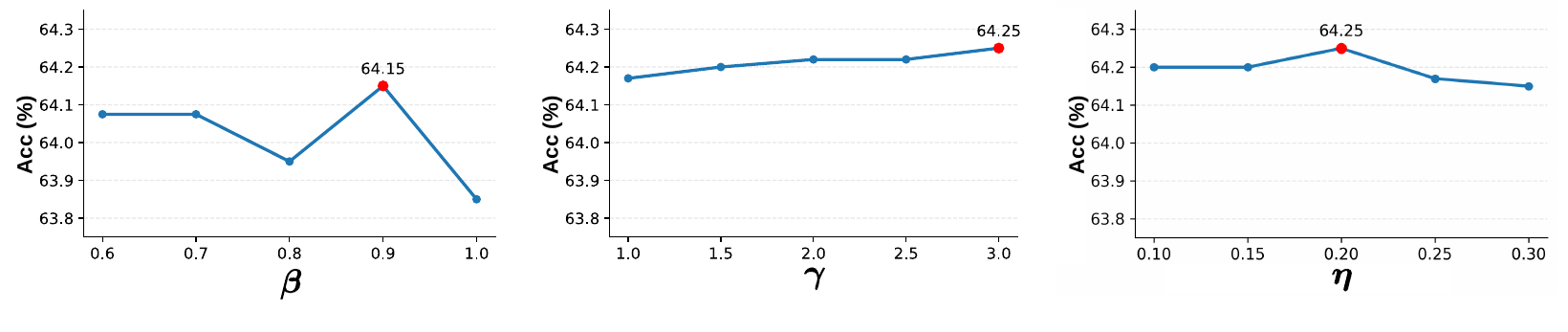}
\caption{Sensitivity analysis of the three principal SoftFER parameters on AffectNet+ validation accuracy. Left: soft-label coefficient $\beta$, with the best CWS result at $\beta=0.9$. Middle: ambiguity exponent $\gamma$, with the best Full-model result at $\gamma=3.0$. Right: maximum residual strength $\eta$, which peaks at $\eta=0.20$. Red markers indicate the selected values.}
\label{fig:beta_gamma_eta}
\end{figure*}

\paragraph{Cross-dataset evaluation.}
To assess transfer beyond AffectNet+, we evaluate Base, CWS, and Full on FER2013, RAF-DB, ExpW, and MMAFEDB using their categorical labels. These datasets are used only for cross-dataset evaluation, without retraining, to measure the transferability of the learned CWS and LFE representations.

\subsection{Comparison with State-of-the-Art Methods}
\label{sec:sota_comparison}
Table~\ref{tbl:sota_models_acc} compares SoftFER with representative recent FER methods on the full eight-class AffectNet+ evaluation. SoftFER achieves 64.25\%, the highest value shown in the table. It improves over POSTER++ from 63.77\% to 64.25\% (+0.48 pp), over POSTER by 0.91 pp, over Ada-DF by 2.25 pp, over the QCS result by 0.80 pp, and over D$^3$FER by 1.87 pp.

\begin{table}[b]
\caption{Overall performance on the eight-class AffectNet+ validation set. Base denotes our retrained POSTER++ backbone, CWS adds Compatibility-Weighted Soft-Label Supervision, and Full combines CWS with LFE. All metrics are reported in percent.}
\label{tbl:general_accuracy}
\resizebox{\linewidth}{!}{
\setlength{\tabcolsep}{9pt}
\begin{tabular}{lcccc}
\hline
\textbf{Model} & \textbf{Acc} &
\textbf{Prec} & \textbf{Rec} & \textbf{F1} \\
\hline
POSTER++ (Original) & 63.78 & 64.13 & 63.78 & 63.83 \\
Base & 63.62 & 63.76 & 63.62 & 63.58 \\ 
CWS & 64.15 & 64.32 & 64.15 & 64.10  \\
Full & \textbf{64.25} & \textbf{64.43} & \textbf{64.25} & \textbf{64.20} \\
\hline
\end{tabular}
}
\end{table}

This improvement is achieved with only a small increase in model size: 43.79M parameters compared with 43.70M for POSTER++. More importantly, the source of improvement differs from methods that infer uncertainty only from the model or generate a replacement label distribution. SoftFER directly exploits the multi-emotion soft-labels provided by AffectNet+, but does so conservatively: soft supervision is compatibility-weighted, the hard-label task remains primary, and the local branch is bounded by an ambiguity-dependent residual.

\subsection{Overall Performance and Component Contributions}
\label{sec:overall_component_results}
Table~\ref{tbl:general_accuracy} shows the Accuracy, Precision, Recall, and F1-score of the original POSTER++, our retrained Base model, the CWS configuration, and the Full model (CWS+LFE). The Base model reaches 63.62\% accuracy. Adding CWS increases accuracy to 64.15\%, while Precision and F1 rise from 63.76\% and 63.58\% to 64.32\% and 64.10\%, respectively. LFE then raises the final accuracy to 64.25\% and provides the best Precision (64.43\%) and F1 (64.20\%). The agreement among these metrics indicates that the gain is not caused by improving only one dominant class.

The subset analysis in Table~\ref{tbl:accuracy_on_subsets} separates the contributions more clearly. AffectNet+ defines the \emph{Easy} subset as samples for which the hard-label matches the highest-probability soft-label emotion, the \emph{Challenging} subset as samples for which the hard-label is ranked second or third in the soft-label vector, and the \emph{Difficult} subset as samples for which the hard-label falls outside the top three soft-label predictions. CWS improves the Base model on every AffectNet+ subset: +0.53 pp overall, +0.61 pp on Easy, +0.58 pp on Challenging, and +0.30 pp on Difficult. This consistent gain supports the first contribution: AffectNet+ soft-label information is useful when its influence is controlled according to compatibility rather than being applied uniformly.

\begin{table}[b]
\centering
\caption{Incremental contribution of the proposed components across AffectNet+ subsets. Values on the arrows denote the accuracy change in percentage points (pp) from Base to CWS, and from CWS to Full (CWS+LFE).}
\label{tbl:accuracy_on_subsets}
\resizebox{\linewidth}{!}{
\setlength{\tabcolsep}{10pt}
\begin{tabular}{lcccc}
\toprule
\textbf{Model} & \textbf{All} & \textbf{Easy} &
\textbf{Challenging} & \textbf{Difficult} \\
\midrule

\rule{0pt}{2.0ex}
Base
& \tikzmarknode{bAll}{63.62}
& \tikzmarknode{bEasy}{83.20}
& \tikzmarknode{bChal}{60.16}
& \tikzmarknode{bDiff}{36.51} \\[0.0ex]

\rule{0pt}{6.0ex}
CWS
& \tikzmarknode{sAll}{64.15}
& \tikzmarknode{sEasy}{83.81}
& \tikzmarknode{sChal}{60.74}
& \tikzmarknode{sDiff}{36.81} \\[0.0ex]

\rule{0pt}{6.0ex}
Full
& \tikzmarknode{fAll}{\textbf{64.25}}
& \tikzmarknode{fEasy}{\textbf{83.88}}
& \tikzmarknode{fChal}{\textbf{60.81}}
& \tikzmarknode{fDiff}{\textbf{37.01}} \\

\hline
\end{tabular}

\begin{tikzpicture}[
    remember picture,
    overlay,
    gain/.style={
        ->,
        >=stealth,
        thick,
        shorten <=1.5mm,
        shorten >=1.5mm
    },
    every node/.style={font=\footnotesize}
]

\draw[gain]
(bAll.south)
--
node[right]{\textcolor{darkgreen}{\textbf{+0.53}}}
(sAll.north);

\draw[gain]
(bEasy.south)
--
node[right]{\textcolor{darkgreen}{\textbf{+0.61}}}
(sEasy.north);

\draw[gain]
(bChal.south)
--
node[right]{\textcolor{darkgreen}{\textbf{+0.58}}}
(sChal.north);

\draw[gain]
(bDiff.south)
--
node[right]{\textcolor{darkgreen}{\textbf{+0.30}}}
(sDiff.north);

\draw[gain]
(sAll.south)
--
node[right]{\textcolor{darkgreen}{\textbf{+0.10}}}
(fAll.north);

\draw[gain]
(sEasy.south)
--
node[right]{\textcolor{darkgreen}{\textbf{+0.07}}}
(fEasy.north);

\draw[gain]
(sChal.south)
--
node[right]{\textcolor{darkgreen}{\textbf{+0.07}}}
(fChal.north);

\draw[gain]
(sDiff.south)
--
node[right]{\textcolor{darkgreen}{\textbf{+0.20}}}
(fDiff.north);

\end{tikzpicture}
}
\end{table}

Adding LFE further improves the overall result by +0.10 pp, with additional gains of +0.07 pp on Easy, +0.07 pp on Challenging, and +0.20 pp on Difficult. The Full model therefore increases from 64.15\% to 64.25\%. Because LFE is controlled by the predicted ambiguity score rather than the dataset-provided Easy/Challenging/Difficult labels, we next analyze its effect directly according to ambiguity.

\begin{table}[b]
\centering
\caption{Effect of Soft-Label-Guided Local Facial Evidence (LFE) under low- and high-ambiguity samples. Gain denotes Full minus CWS accuracy in percentage points. Low and High groups are defined using ambiguity-score thresholds of 0.50.}
\label{tbl:ambiguity_based_gain}
\resizebox{\linewidth}{!}{
\setlength{\tabcolsep}{8pt}
\begin{tabular}{llrrrr}
\toprule
\textbf{Split} & \textbf{Ambiguity} & \textbf{\# Samples} &
\textbf{CWS} & \textbf{Full} &
\textbf{Gain} \\
\midrule

\multirow{3}{*}{\rotatebox{90}{Train}}
& Low    & 173,585  & 85.32 & 85.59 & \textcolor{darkgreen}{\textbf{+0.27}} \\
& High   & 114,066 & 45.88 & 46.09 & \textcolor{darkgreen}{\textbf{+0.21}} \\
& All    & 287,651 & 69.68 & 69.93 & \textcolor{darkgreen}{\textbf{+0.25}} \\

\midrule

\multirow{3}{*}{\rotatebox{90}{Val}}
& Low    & 1,569   & 67.43 & 67.43 &  0.00 \\
& High   & 2,431 & 62.03 & 62.19 & \textcolor{darkgreen}{\textbf{+0.16}} \\
& All    & 4,000 & 64.15 & 64.25 & \textcolor{darkgreen}{\textbf{+0.10}} \\

\bottomrule
\end{tabular}
}
\end{table}

\subsection{Ambiguity-Level Analysis}
\label{sec:ambiguity_analysis}
We use a threshold of 0.5 on the ambiguity score in Eq.~\ref{eq:ambiguity_score} and divide samples into two groups: Low ambiguity ($a_i^{amb}<0.5$) and High ambiguity ($a_i^{amb}\geq0.5$). Table~\ref{tbl:ambiguity_based_gain} compares CWS and Full within these groups.

On the validation set, LFE leaves Low-ambiguity accuracy unchanged at 67.43\%, while High-ambiguity accuracy increases from 62.03\% to 62.19\% (+0.16 pp). The High-ambiguity group contains 2,431 of the 4,000 validation images, so the positive effect is concentrated in the samples for which the branch is designed to apply stronger local correction. The same pattern is observed during training: Full improves Low ambiguity by +0.27 pp and High ambiguity by +0.21 pp, producing an overall training gain of +0.25 pp.

The learned regional contributions provide another view of the local mechanism. Averaged over the learned region weights, the eyes/eyebrows receive 0.21, the nose 0.37, and the mouth 0.42. The mouth therefore receives the largest average contribution, followed by the nose, while the eye region still provides complementary evidence. These weights are not manually assigned; they emerge from the soft-label-conditioned region scoring in Eq.~\ref{eq:region_weighting}.

\begin{figure}[t]
\centering
\includegraphics[width=0.80\linewidth]{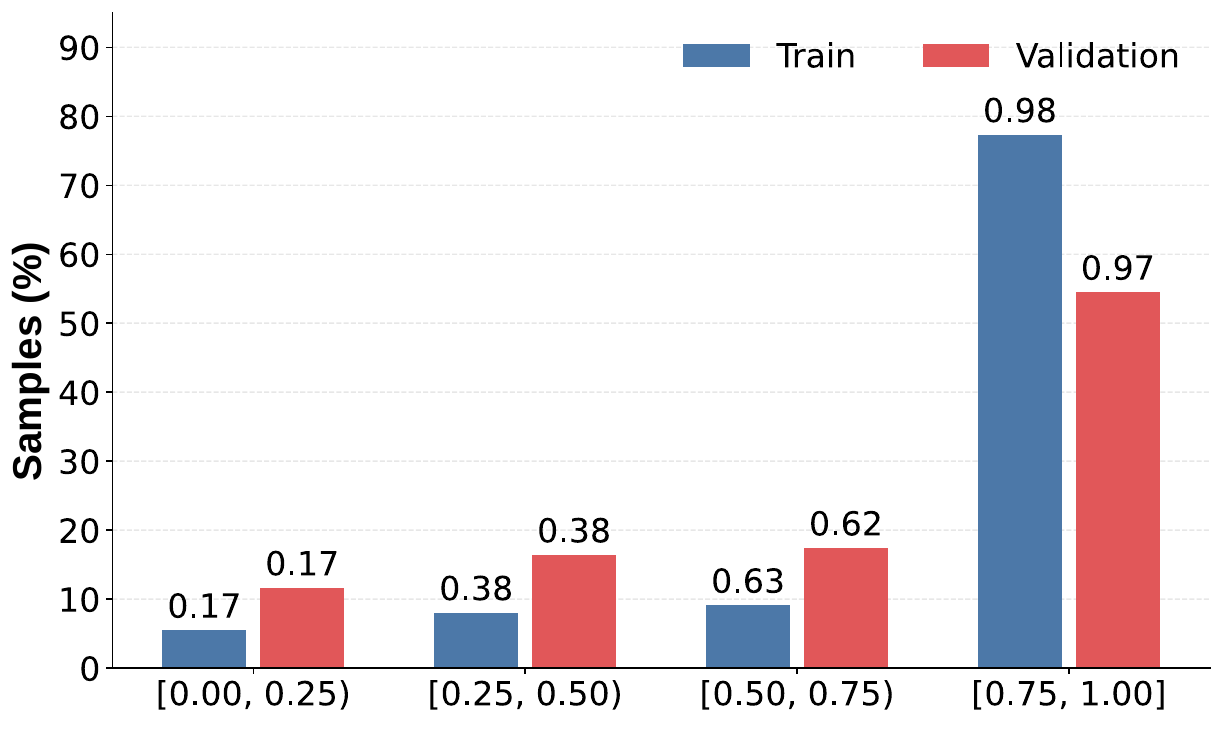}
\caption{Compatibility-weight analysis for CWS. Bars show sample percentages across four $w_i$ intervals, with average weights above. The distribution supports continuous sample-specific weighting. For example, 5\% of training samples have $w_i\in[0,0.25)$, averaging 0.17.}
\label{fig:compatibility_weight}
\end{figure}

\subsection{Ablation and Soft-Label Diagnostics}
\label{sec:ablation}
Figure~\ref{fig:beta_gamma_eta} studies the three principal control parameters of SoftFER. The CWS coefficient $\beta$ (Eq.~\ref{eq:cws}) determines the global strength of compatibility-weighted soft-label supervision, the exponent $\gamma$ (Eq.~\ref{eq:ambiguity_score}) controls how strongly the top-two soft-score margin is converted into ambiguity, and $\eta$ (Eq.~\ref{eq:ambiguity_score}) bounds the maximum contribution of the local residual. For $\beta$, accuracy peaks at 64.15\% when $\beta=0.9$, while larger weighting ($\beta=1.0$) degrades performance. With $\beta$ fixed, increasing $\gamma$ improves the Full model from 64.17\% at 1.0 to its best value of 64.25\% at $\gamma=3.0$. Finally, the $\eta$ sweep peaks at 64.25\% for $\eta=0.20$; both weaker and stronger residual bounds reduce accuracy. We therefore use $\beta=0.9$, $\gamma=3.0$, and $\eta=0.20$ in the final configuration.

Figure~\ref{fig:compatibility_weight} examines the sample-specific compatibility weights $w_i$ (in Eq.~\ref{eq:cws}). Most training samples fall in the highest interval $[0.75,1.00]$, where the average compatibility is approximately 0.98; the validation distribution is also concentrated in this interval with an average near 0.97. At the same time, lower-weight intervals remain populated, especially in validation. This is precisely the situation CWS is designed for: many samples provide strongly compatible soft supervision, while a non-negligible subset contains weaker agreement and should contribute less to the auxiliary objective.

\subsection{Cross-Dataset Evaluation}
\label{sec:cross_dataset}
\begin{figure}[t]
\centering
\includegraphics[width=0.9\linewidth]{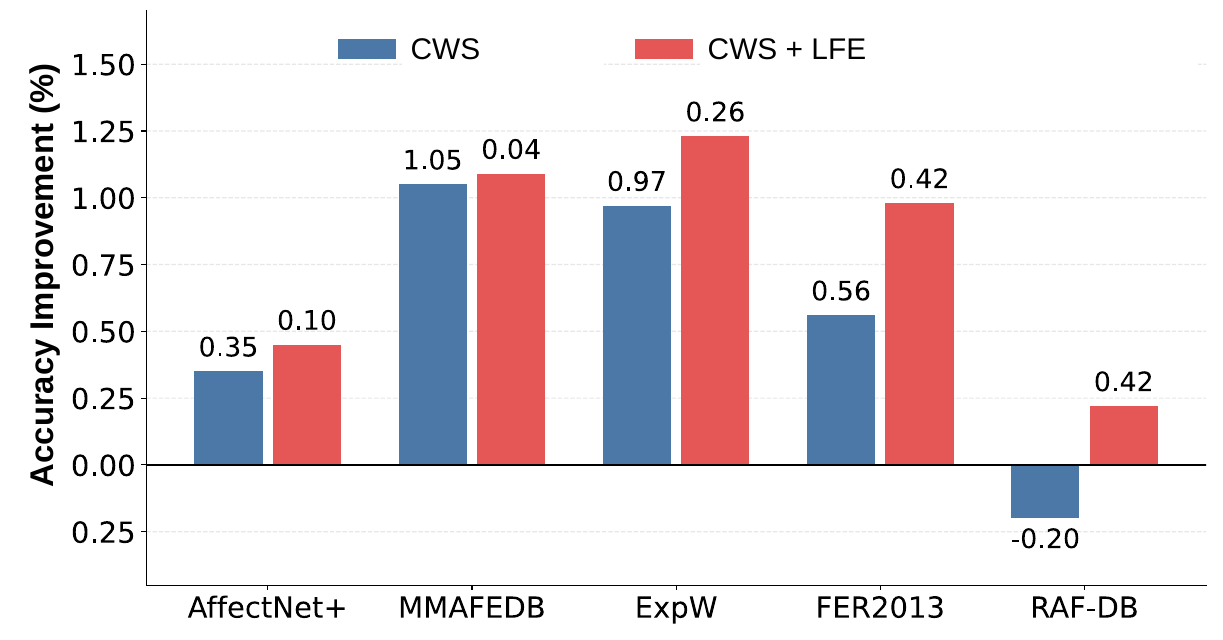}
\caption{Cross-dataset accuracy gains over the Base model. CWS shows the contribution of soft-label supervision, while CWS+LFE shows the Full-model gain after adding local facial evidence. The Full model improves accuracy on all four external datasets.}
\label{fig:cross_dataset_gain_evaluation}
\end{figure}

Table~\ref{tbl:cross_dataset_accuracy_improvement} and Fig.~\ref{fig:cross_dataset_gain_evaluation} evaluate the Base, CWS, and Full (CWS+LFE) configurations on FER2013, RAF-DB, ExpW, and MMAFEDB. As Table~\ref{tbl:cross_dataset_accuracy_improvement} shows, the Full model improves over the Base model on every external dataset: +0.98 pp on FER2013, +0.22 pp on RAF-DB, +1.23 pp on ExpW, and +1.09 pp on MMAFEDB. This matters because the AffectNet+ soft-labels are available during training, whereas the external benchmarks are evaluated using their conventional categorical labels. The improvement therefore indicates that the learned representation remains useful beyond the benchmark on which the soft-label vectors were provided.

\begin{table}[b]
\caption{Cross-dataset evaluation of the Base, CWS, and Full (CWS + LFE) models. Results report classification accuracy (\%) on AffectNet+, FER2013, RAF-DB, ExpW, and MMAFEDB.}
\label{tbl:cross_dataset_accuracy_improvement}
\resizebox{\linewidth}{!}{
\setlength{\tabcolsep}{7pt}
\begin{tabular}{lcccc}
\hline
\textbf{Dataset} & \textbf{Base} &
\textbf{CWS} & \textbf{Full} & \textbf{Improvement} \\
\hline
AffectNet+~\cite{fard2025affectnet+} & 63.62 & 64.15 & 64.25 & \textcolor{darkgreen}{\textbf{+0.63}}\\
FER2013~\cite{goodfellow2013challenges} & 55.14 & 55.70 & 56.12 & \textcolor{darkgreen}{\textbf{+0.98}}\\
RAF-DB~\cite{li2017reliable} & 72.95 & 72.75 & 73.17 &  \textcolor{darkgreen}{\textbf{+0.22}}\\
ExpW~\cite{zhang2018facial} & 51.20 & 52.17 & 52.43 & \textcolor{darkgreen}{\textbf{+1.23}}\\
MMAFEDB~\cite{mahmoudima_mmafedb} & 38.51 & 39.56 & 39.60 & \textcolor{darkgreen}{\textbf{+1.09}} \\
\hline
\end{tabular}
}
\end{table}

\begin{figure*}[t]
\centering
\includegraphics[width=0.9\linewidth]{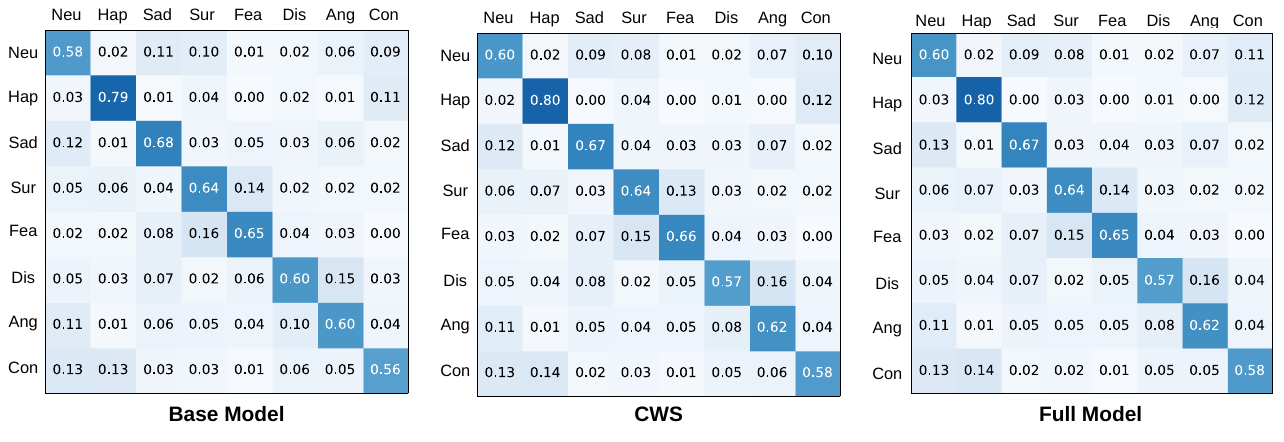}
\caption{Normalized confusion matrices for Base, CWS, and Full on AffectNet+ validation. The models preserve class structure while redistributing errors. Subset-wise matrices are provided in the supplementary material.}
\label{fig:conf_matrix}
\end{figure*}

Figure~\ref{fig:cross_dataset_gain_evaluation} further reveals the component-wise behavior across datasets. CWS supplies most of the gain on MMAFEDB and ExpW, while adding LFE provides further improvement on FER2013 and ExpW and recovers the small CWS-only degradation on RAF-DB. On MMAFEDB, the local branch adds only a small increment, suggesting that the two contributions are complementary but their relative importance varies with the target domain.

\subsection{Class-Level Analysis}
\label{sec:class_level}
Figure~\ref{fig:conf_matrix} compares the normalized class-level confusion matrices of Base, CWS, and Full on the overall validation set. The dominant diagonal structure is preserved across configurations, while the proposed components redistribute errors rather than simply shifting predictions toward one expression. The Full model retains the gains introduced by CWS for several classes and applies smaller corrections through LFE. This behavior is consistent with the protected residual design: LFE is intended to refine selected ambiguous predictions, not to replace the global classifier.

\subsection{Discussion}
\label{sec:discussion}
The experiments show distinct roles for the two proposed components. CWS provides the larger and more consistent global gain, improving the retrained POSTER++ baseline from 63.62\% to 64.15\% and increasing accuracy on every AffectNet+ difficulty subset. The compatibility analysis supports continuous weighting: most soft-labels agree with the hard class, but some do not, making uniform soft supervision less appropriate.

\begin{figure*}[t]
\centering
\includegraphics[width=1.0\linewidth]{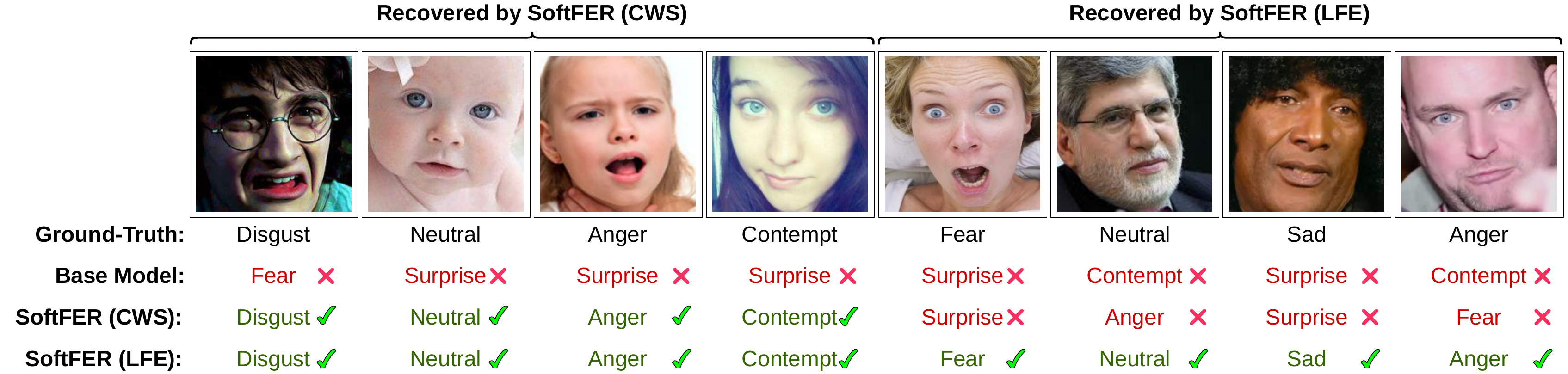}
\caption{Some of the examples that SoftFER correctly recovered the right labels, misclassified by the base model.}
\label{fig:samples}
\end{figure*}

LFE adds a smaller overall gain, but its effect is clearer for higher-ambiguity samples. The High-ambiguity validation group improves by 0.16 pp, while Low ambiguity remains unchanged. This matches the bounded-residual design: clear predictions remain stable, whereas ambiguous samples rely more strongly on local facial cues. The learned region weights also show that LFE is not limited to a fixed crop; all three regions contribute, with the mouth and nose receiving the largest average weights. Figure~\ref{fig:samples} illustrates examples misclassified by the base model and recovered by SoftFER.

Finally, the complete framework improves over the Base model on all four external datasets. These findings support the central premise of SoftFER: multi-emotion soft-labels serve as richer supervision and as a signal for when stronger local facial analysis is needed. Additional subset-wise confusion matrices and implementation analysis are provided in the supplementary material. 

\section{Conclusion}
\label{sec:conclusion}
We presented SoftFER, a human-inspired FER framework that uses AffectNet+ multi-emotion soft-labels while preserving categorical FER as the primary task. CWS enriches representation learning through sample-specific compatibility weighting, while LFE uses the learned soft-label structure to estimate ambiguity, weight local facial regions, and selectively refine predictions through a protected residual. The final model reaches 64.25\% accuracy on eight-class AffectNet+ with only a small parameter increase over POSTER++, improves the Base model across four external FER datasets, and shows its strongest local-correction gain on highly ambiguous samples. These results indicate that perceptually meaningful soft-labels can recover information lost in a one-hot formulation. Future work will explore richer ambiguity measures, adaptive correction strength, loss-weight optimization, and transfer to other affective and multimodal tasks.

\section*{LLM Usage Statement}

ChatGPT (OpenAI) was used to assist with manuscript editing and implementation. It supported improvements in readability, grammar, and wording, and helped generate, refine, and debug portions of the implementation code. The research idea, methodology, experiments, evaluation, and conclusions were developed by the authors. All LLM-assisted text and code were reviewed and verified by the authors, who take full responsibility for the work.

{
    \small
    \bibliographystyle{ieeenat_fullname}
    \bibliography{main}
}

\clearpage
\setcounter{page}{1}
\maketitlesupplementary

\section{Additional Experimental Results}
\label{sup:additional_results}

This supplementary material provides additional experiments and analyses that complement the main paper. We first examine the stability of SoftFER across repeated runs, evaluate whether the proposed components transfer to a different backbone, and study their behavior under a seven-expression setting. We then provide extended subset-level metrics and class-wise confusion matrices for the AffectNet+ Easy, Challenging, and Difficult subsets.

\subsection{Repeated-Run Stability Analysis}
\label{sup:repeated_run_stability_analysis}

To evaluate the stability of the reported improvements, we repeated the training procedure three times for the Base, CWS, and Full (CWS+LFE) configurations using the same experimental protocol. Table~\ref{tbl:stability_check_on_model} reports the accuracy of each run together with the mean and standard deviation.

\begin{table}[b]
\caption{Accuracy (\%) over three independent runs on the AffectNet+ validation set. Mean and standard deviation are computed across the three runs.}
\label{tbl:stability_check_on_model}
\resizebox{\linewidth}{!}{
\setlength{\tabcolsep}{10pt}
\begin{tabular}{lcccc}
\toprule
\textbf{Model} & \textbf{Run 1} & \textbf{Run 2} & \textbf{Run 3} & \textbf{Mean $\pm$ Std} \\
\midrule
POSTER++            & 63.60 & 63.62 & 63.57 & $63.60 \pm 0.03$ \\
CWS             & 64.15 & 64.07 & 64.15 & $64.12 \pm 0.05$ \\
CWS+LFE         & 64.25 & 64.20 & 64.22 & $\mathbf{64.22 \pm 0.03}$ \\
\bottomrule
\end{tabular}
}
\end{table}

The repeated runs show that the improvements introduced by CWS and LFE are consistent across training runs. The Base model achieves a mean accuracy of 63.60\%, whereas CWS increases the mean accuracy to 64.12\%, corresponding to an average gain of 0.52 percentage points. Adding LFE further increases the mean accuracy to 64.22\%, yielding an overall mean improvement of 0.62 percentage points over the Base model. The standard deviations remain small across all three configurations ($0.03$--$0.05$ percentage points), indicating low run-to-run variability.

The accuracies reported in the main paper (63.62\%, 64.15\%, and 64.25\% for Base, CWS, and Full, respectively) correspond to the best observed runs, whereas Table~\ref{tbl:stability_check_on_model} reports the mean and standard deviation across all three runs. The repeated-run results therefore show that the improvements reported in the main paper are consistent with the overall training behavior rather than being isolated outcomes from a single run.

\subsection{Generalization to a Different Backbone}
\label{sup:generalization_to_a_different_backbone}

The main experiments use POSTER++ as the backbone. To investigate whether the proposed SoftFER components are specific to this architecture, we additionally apply the same methodology to ResNet-50~\cite{he2016deep}.

The ResNet-50 model is first trained using only the conventional hard-label FER objective and achieves 58.20\% accuracy on the AffectNet+ validation set. Adding CWS as an auxiliary soft-label supervision branch increases accuracy to 58.82\%, corresponding to a gain of 0.62 percentage points over the ResNet-50 baseline. Incorporating LFE on top of CWS further improves accuracy to 59.00\%, providing an additional gain of 0.18 percentage points and an overall improvement of 0.80 percentage points over the baseline. Table~\ref{tbl:resnet_generalization} summarizes these results.

\begin{table}[b]
\caption{Transfer of the proposed SoftFER components to a ResNet-50 backbone on AffectNet+ validation. Gain denotes the incremental improvement over the preceding configuration.}
\label{tbl:resnet_generalization}
\resizebox{0.91\linewidth}{!}{
\setlength{\tabcolsep}{10pt}
\begin{tabular}{lcc}
\toprule
\textbf{Model} & \textbf{Accuracy (\%)} & \textbf{Gain (pp)} \\
\midrule
ResNet Base        & 58.20 & -- \\
ResNet + CWS       & 58.82 & +0.62 \\
ResNet + CWS + LFE & \textbf{59.00} & +0.80 \\
\bottomrule
\end{tabular}
}
\end{table}

This experiment provides evidence that the effectiveness of SoftFER is not limited to POSTER++. The same progression observed with the primary backbone is reproduced with ResNet-50: CWS provides the larger initial improvement through compatibility-weighted soft-label supervision, while LFE contributes an additional gain through ambiguity-guided local refinement. The complete framework improves the ResNet-50 baseline by 0.80 percentage points while preserving the primary hard-label FER task. This result provides additional evidence of backbone transferability and suggests that CWS and LFE are not inherently tied to the POSTER++ architecture.

\subsection{Seven-Class Evaluation}
\label{sup:seven_class}

We additionally evaluate SoftFER under a seven-expression setting by excluding Contempt from the hard-label FER task. Under this configuration, the POSTER++ Base model achieves 67.28\% accuracy. Adding CWS increases accuracy to 67.48\%, corresponding to a gain of 0.20 percentage points, while incorporating LFE further improves the Full model to 67.54\%. The complete model therefore improves the seven-class Base model by 0.26 percentage points.

This experiment provides an additional indication that the proposed components remain beneficial when the categorical FER task contains seven rather than eight expressions. However, the result should be interpreted with caution because AffectNet+ provides soft-label annotations over eight emotions, including Contempt. Removing Contempt from the categorical hard-label task is straightforward, whereas an equivalent set of soft-label annotations collected specifically under a seven-expression setting is not available.

In particular, simply excluding the Contempt component from an existing eight-dimensional soft-label vector is not necessarily equivalent to collecting soft-label judgments when only seven expression categories are available to the annotators. The relative scores assigned to the remaining emotions could differ under such a protocol. We therefore treat this experiment as an auxiliary robustness analysis rather than a fully matched seven-class soft-label evaluation. A rigorous seven-expression evaluation would ideally require soft-label annotations collected specifically under the same seven-class setting.

\subsection{Extended Subset-Level Analysis}
\label{sup:subset_analysis}

To complement the overall and subset-level accuracy results in the main paper, we provide macro and weighted Precision, Recall, and F1-score measurements for the Full model across the AffectNet+ difficulty subsets.

\begin{table*}[t]
\centering
\caption{Performance of the Full model (CWS+LFE) across AffectNet+ difficulty subsets. P, R, and F1 denote Precision, Recall, and F1-score, respectively; all values are reported in percent.}
\label{tbl:subset_acc_analysis}
\resizebox{\textwidth}{!}{
\setlength{\tabcolsep}{15pt}
\begin{tabular}{lccccccc}
\toprule
\textbf{Subset} & \textbf{Acc.} &
\textbf{Macro P} & \textbf{Macro R} & \textbf{Macro F1} &
\textbf{Weighted P} & \textbf{Weighted R} & \textbf{Weighted F1} \\
\midrule
All & 64.25 & 64.43 & 64.25 & 64.20 & 64.43 & 64.25 & 64.20 \\
Easy & 83.88 & 78.24 & 84.43 & 80.09 & 86.53 & 83.88 & 84.50 \\
Challenging & 60.81 & 55.67 & 54.75 & 54.38 & 66.14 & 60.81 & 62.88 \\
Difficult & 37.01 & 35.59 & 33.02 & 33.30 & 43.14 & 37.01 & 39.23 \\
\bottomrule
\end{tabular}
}
\end{table*}

Table~\ref{tbl:subset_acc_analysis} shows that performance decreases progressively with subset difficulty. The Easy subset reaches 83.88\% accuracy and 84.50\% weighted F1, while the Challenging subset reaches 60.81\% accuracy and 62.88\% weighted F1. The Difficult subset achieves 37.01\% accuracy and 39.23\% weighted F1. The macro scores decrease more sharply than the corresponding weighted scores on the harder subsets, indicating that class imbalance can partially mask the difficulty of less frequent expression categories when only weighted averages are considered.

\begin{figure*}[t]
\centering
\includegraphics[width=1.0\linewidth]{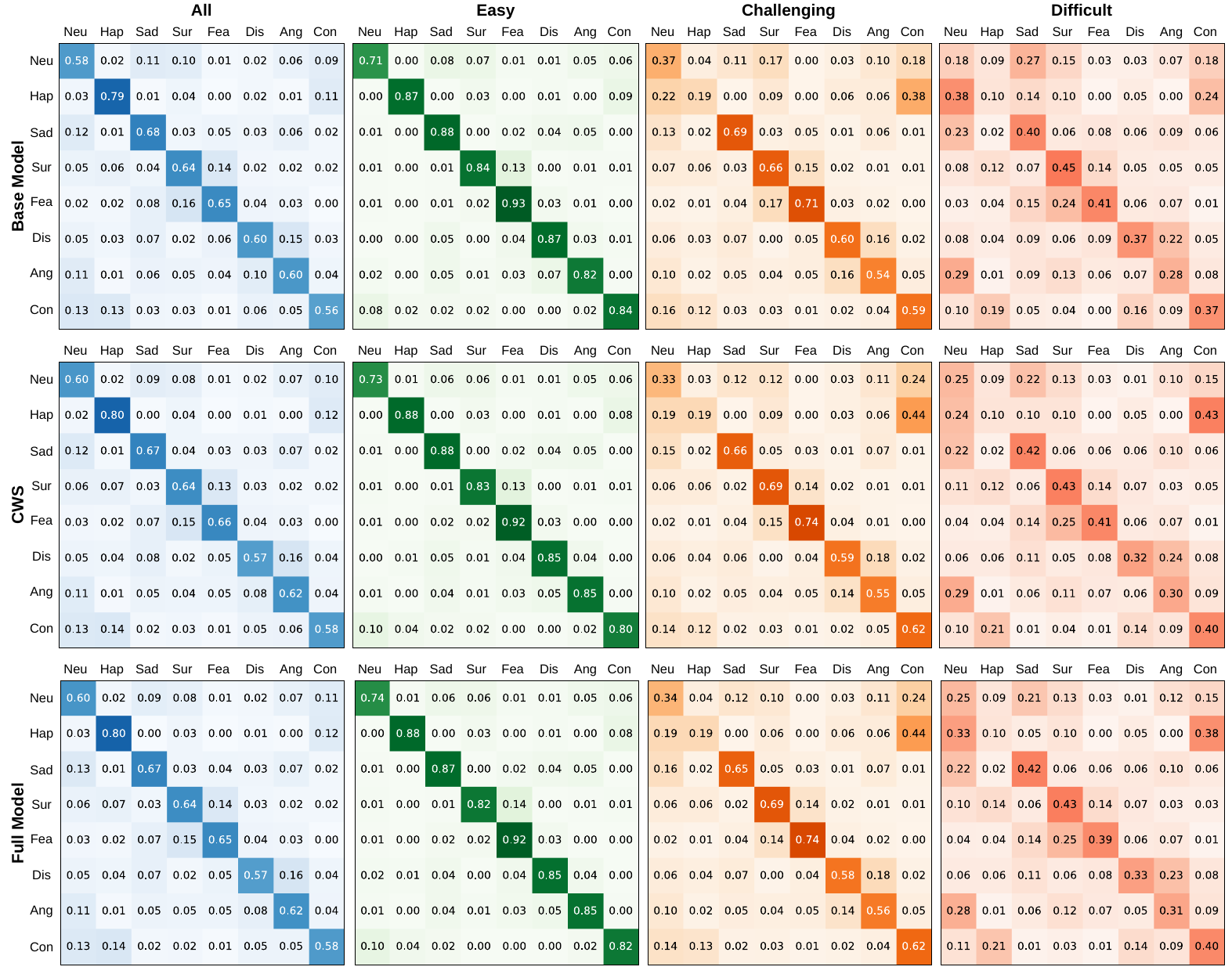}
\caption{Normalized confusion matrices for Base, CWS, and Full (CWS+LFE) across the All, Easy, Challenging, and Difficult AffectNet+ subsets. Class confusions increase with expression difficulty, while CWS and LFE redistribute errors across classes and subsets.}
\label{fig:subset_based_conf_matrix}
\end{figure*}

To further examine class-level behavior, Fig.~\ref{fig:subset_based_conf_matrix} presents normalized confusion matrices for Base, CWS, and Full (CWS+LFE) across the All, Easy, Challenging, and Difficult subsets.

The Easy subset exhibits a strongly diagonal structure for all three configurations, indicating that dominant expressions are recognized reliably when the facial evidence is relatively clear. In contrast, the Challenging and Difficult subsets contain substantially more off-diagonal mass, particularly among visually related expressions, consistent with their lower aggregate performance.

The Full model does not uniformly improve every entry of the confusion matrices. This behavior is expected because LFE performs selective residual correction rather than globally modifying all predictions. Its effect depends on the ambiguity estimated from the predicted soft-label structure. Consequently, improvements are distributed across classes and difficulty levels rather than appearing as a uniform increase throughout the matrices.

\end{document}